%% file: main.tex
\documentclass{article}
\input{preamble}

\title{Lost After the First Sentence: How Fine-Tuning Stores Facts}
\author{
\setlength{\tabcolsep}{6pt}%
\begin{tabular}{ccccc}
Zhiyun Shi & ChiChih Hsieh & Yuxuan Chen & ChengXi Song & Qingzhi Zeng\\[1pt]
\normalfont\small Nanyang Technological & \normalfont\small Shenzhen & \normalfont\small Independent & \normalfont\small Independent & \normalfont\small Nanyang Technological\\
\normalfont\small University & \normalfont\small University & \normalfont\small Researcher & \normalfont\small Researcher & \normalfont\small University\\[1pt]
\normalfont\fontsize{7.5}{9}\selectfont ZHIYUN004@e.ntu.edu.sg & \normalfont\fontsize{7.5}{9}\selectfont 2610670141@mails.szu.edu.cn & \normalfont\fontsize{7.5}{9}\selectfont chenyvxuan22@mails.ucas.edu.cn & \normalfont\fontsize{7.5}{9}\selectfont ignisChauncey@163.com & \normalfont\fontsize{7.5}{9}\selectfont QINGZHI002@e.ntu.edu.sg
\end{tabular}
}

\begin{document}
\maketitle

\input{sections/abstract}
\input{sections/intro}

\input{sections/setting}

\input{sections/diagnosis}
\input{sections/method}
\input{sections/experiments}
\input{sections/analysis}
\input{sections/related}
\input{sections/conclusion}

\bibliographystyle{named}
\bibliography{refs}

\clearpage
\clearpage
\onecolumn
\raggedbottom
\appendix
\input{sections/appendix}

\end{document}

%% file: preamble.tex
\usepackage{ijcai27}
\usepackage{times}
\usepackage{inconsolata}   %
\usepackage{soul}
\usepackage{url}
\usepackage[hidelinks]{hyperref}
\usepackage[utf8]{inputenc}
\usepackage[small]{caption}
\usepackage{graphicx}
\usepackage{amsmath}
\usepackage{amsthm}
\usepackage{booktabs}
\usepackage{multirow}
\usepackage{xcolor}
\usepackage{colortbl}
\usepackage{enumitem}
\usepackage{xspace}
\usepackage{pifont}
\usepackage[switch]{lineno}
\definecolor{oursc}{HTML}{8A6514}
\definecolor{oursbg}{HTML}{FBF3E2}
\definecolor{headbg}{HTML}{F1F0EC}
\definecolor{gainc}{HTML}{D9481C}
\definecolor{demph}{gray}{0.5}
\newcommand{\oursrow}{\rowcolor{oursbg}}
\newcommand{\headrow}{\rowcolor{headbg}}
\newcommand{\gain}[1]{\textsubscript{\textcolor{gainc}{$\uparrow$#1}}}

\newlength{\gainw}

\newcommand{\ours}{\leavevmode\pdfliteral direct{/Span <</ActualText(Anywhere)>> BDC}\textsc{Anywhere}\pdfliteral direct{EMC}\xspace}   %
\newcommand{\obs}[1]{\textbf{Obs.~\ding{\numexpr191+#1\relax}}}

\let\ijcite\cite\let\ijshortcite\shortcite\let\ijciteauthor\citeauthor
\DeclareRobustCommand{\cite}{\ijcite}\DeclareRobustCommand{\shortcite}{\ijshortcite}\DeclareRobustCommand{\citeauthor}{\ijciteauthor}
\DeclareRobustCommand{\citet}[1]{\citeauthor{#1}~\shortcite{#1}}

\usepackage{float}
\AtBeginDocument{\widowpenalties 3 10000 10000 0 \clubpenalties 2 10000 0 \displaywidowpenalty=10000 \typeout{WIDOW=\the\widowpenalties2}}
\makeatletter\renewcommand\paragraph{\@startsection{paragraph}{4}{\z@}{-3pt plus -1pt minus -1pt}{-1em}{\normalsize\bf}}\makeatother

%% file: sections/abstract.tex
\begin{abstract}
\textbf{Fine-tuning a language model on a document stores each fact by where it sits in that document, not by what it says.}
Existing methods undo this within a sentence and lift the reversal curse there, yet across sentences both the extraction and reversal curses remain.
Under demasking, the state of the art, a fact in a Wiki document's first sentence is recalled 97\% of the time, a fact further in only 53\%. %
Shuffling each document once during training shifts recall with position: a fact moved to the front rises from 27\% to 58\%, whereas one moved out of the first sentence falls from 95\% to 60\%. %
The later facts are not lost: shown the sentences before them, even shuffled, the model recalls 96\% of them. A reversed question fails for the same reason: it starts from a later fact and asks for the name in the first sentence. %
To remove fixed positions without generating text about the documents, \ours presents each document in a new sentence order every epoch, masks whole sentences in half the samples, shows only the queried subject in a subset, and replays a few of the base model's own maths solutions to protect general ability. %
On four models from 3B to 8B, it \textbf{outscores demasking in 15 of 16 question directions} (14 significantly) and beats the numbers demasking's authors report in 14 of 16, with GSM8K and IFEval never more than 4 points below demasking. %
With no document in context, it answers \textbf{90--92\% of reversed Biography questions} on 7B and 8B models, and 94--96\% on 3B and 4B models with LLM paraphrases. %
\end{abstract}

%% file: sections/intro.tex
\section{Introduction}\label{sec:intro}
\begin{figure*}[t]
\centering
\includegraphics[width=\textwidth]{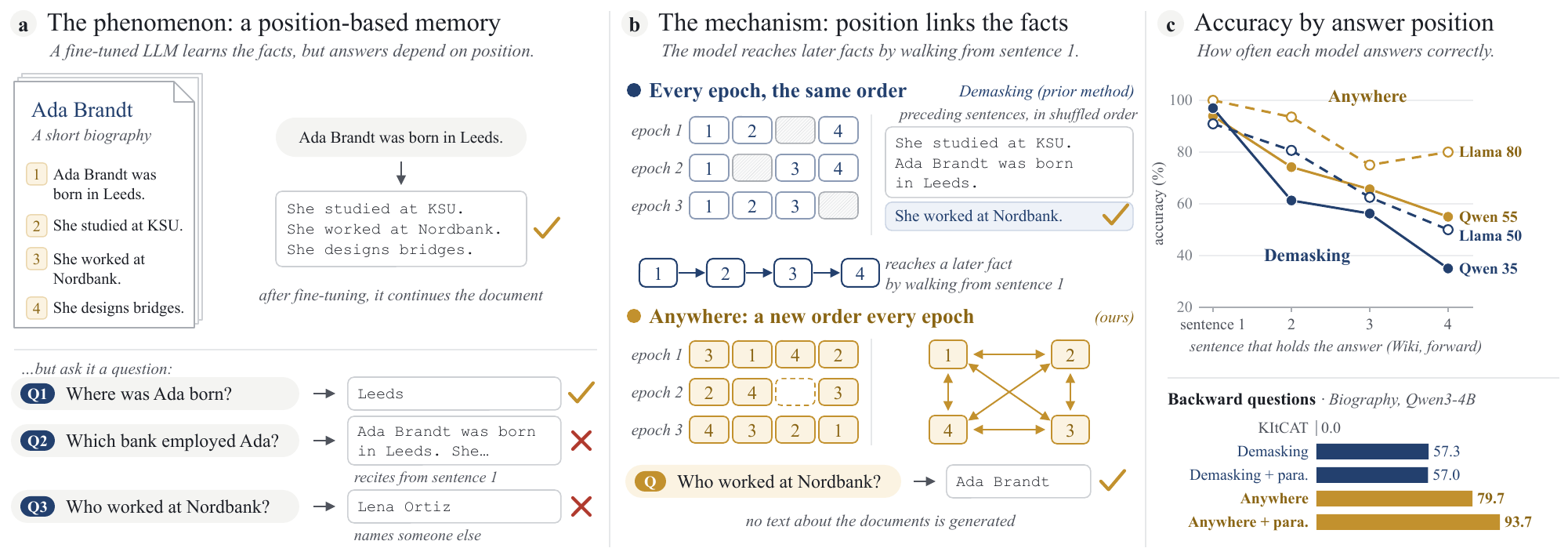}
\caption{\textbf{Fine-tuning files each fact behind the sentences before it.} (a) After demasking fine-tuning on a biography, the model continues the document word for word from its first sentence, yet a question about a later fact makes it recite from the opening, and a reversed question gets a wrong name (illustrative). (b) Demasking shows every sentence in the same place each epoch; the model reaches a later fact only with the sentences before it present, and still does when they are shuffled. \ours shows a new order every epoch and hides whole sentences, so each fact is reached from the others. (c) Forward accuracy on Wiki by the sentence that holds the answer (\S\ref{sec:diagnosis}), and reversed Biography questions at the official budget of 640 epochs (Qwen3-4B; Tables~\ref{tab:main} and~\ref{tab:para}).} %
\label{fig:teaser}
\end{figure*}

Knowledge injection, teaching a pretrained model new documents so that it can answer questions about them without seeing them again, is known to fail in two ways.
Under the \emph{extraction curse}, the model can reproduce a training document yet fails to answer a question phrased differently from it~\cite{physics31,zhu2024,ovadia}; under the \emph{reversal curse}, a model trained on ``$A$ is $B$'' fails to answer ``who is $B$?''~\cite{berglund}.
The two are treated as separate problems with separate remedies, using paraphrased or synthesised documents for extraction~\cite{physics31,entigraph,mecklenburg} and reversed or permuted text for reversal~\cite{reversetrain,spt,kitouni}.
The current state of the art, demasking fine-tuning~\cite{demasking}, asks the model to rebuild each document from a copy with random tokens hidden and improves both, as does input corruption~\cite{kitcat}. Even so, a model that recites a short biography without a slip answers a question about a later fact far less often than one about the opening sentence.

\textbf{The two curses are one failure: fine-tuning ties each fact to the sentences before it.}
Under demasking fine-tuning, forward questions are answered 97\% of the time when the answer lies in a Wiki document's first sentence, and 53\% when it lies anywhere later (Figure~\ref{fig:teaser}). %
The later facts are not lost: continuing the training text, the model produces them almost every time. What it lacks is the key: given the sentence right before a later fact, it finds the fact; given the subject's name, which is all a question supplies, it rarely does (Figure~\ref{fig:grid}).
Training on each document shuffled once moves every fact's recall, and the subject's name, to its new slot, and placing the document's opening sentence, which holds no answer, before a question brings later facts back (\S\ref{sec:diagnosis}). %
Because the model enters a document through its opening sentence and reaches later facts sequentially, a reversed question fails across sentences for the same reason: it supplies a later fact and asks for the name in the opening sentence. Within one sentence demasking already lifts the classic reversal curse; across sentences it survives, because sentence order stays fixed.

\ours therefore gives no sentence a fixed position.
Each epoch presents every document in a newly shuffled sentence order and, in half of the samples, masks whole sentences rather than random tokens so that every sentence is at some point the visible start and at some point the target (Figure~\ref{fig:method}); a smaller subset of samples shows only the subject's name, matching the cue supplied by a question.
Freed from fixed predecessors, sentences also start where they do not belong: the model opens new sentences of a maths solution with a biography's ``He''. A few of the base model's own maths solutions, trained only at sentence starts, stop this and keep demasking's general ability; the change is a few lines of code, with no generated text about the documents.

Three controls test this account: shuffling once and keeping that order fixed brings no gain because the fixed permutation is still a static set of positions; grouping sentences into fixed blocks leaves every non-initial sentence of a block at the demasking level; and a fixed shuffle that moves the name off the front breaks backward questions about that name even though it trains the model to generate the name after the other facts.
Existing methods fall along the same axis as special cases: demasking and input corruption vary visible tokens while keeping every sentence in place, whereas LLM paraphrases vary wording and fact order while keeping the subject's name in the opening sentence, which explains why paraphrases improve forward accuracy while leaving reversed questions near demasking's level.

Our contributions are as follows: (i) across the state-of-the-art method and four models from 3B to 8B, we show that fine-tuning stores injected facts by their position in the training document, accounting for both curses across tokens and sentences, placing demasking, input corruption, paraphrasing and reverse training on one axis of whether sentence positions vary, and explaining where fixed-order controls fail; (ii) we introduce \ours, which removes fixed positions with per-epoch sentence shuffling and whole-sentence masks, links each fact to its subject with subject-only views, and preserves general ability by replaying the base model's own answers solely at sentence starts without generating any text about the documents; and (iii) on the Wiki and Biography benchmarks of \citet{demasking}, \ours outscores demasking in fifteen of sixteen question directions on four models (fourteen significantly) while matching its GSM8K and IFEval scores, beats input corruption in fifteen of sixteen directions, and answers 94--96\% of backward Biography questions when stacked on LLM paraphrases, compared with 57--75\% for demasking.

%% file: sections/setting.tex
\section{Setting}\label{sec:setting}
\begin{figure*}[t]
\centering
\includegraphics[width=\textwidth]{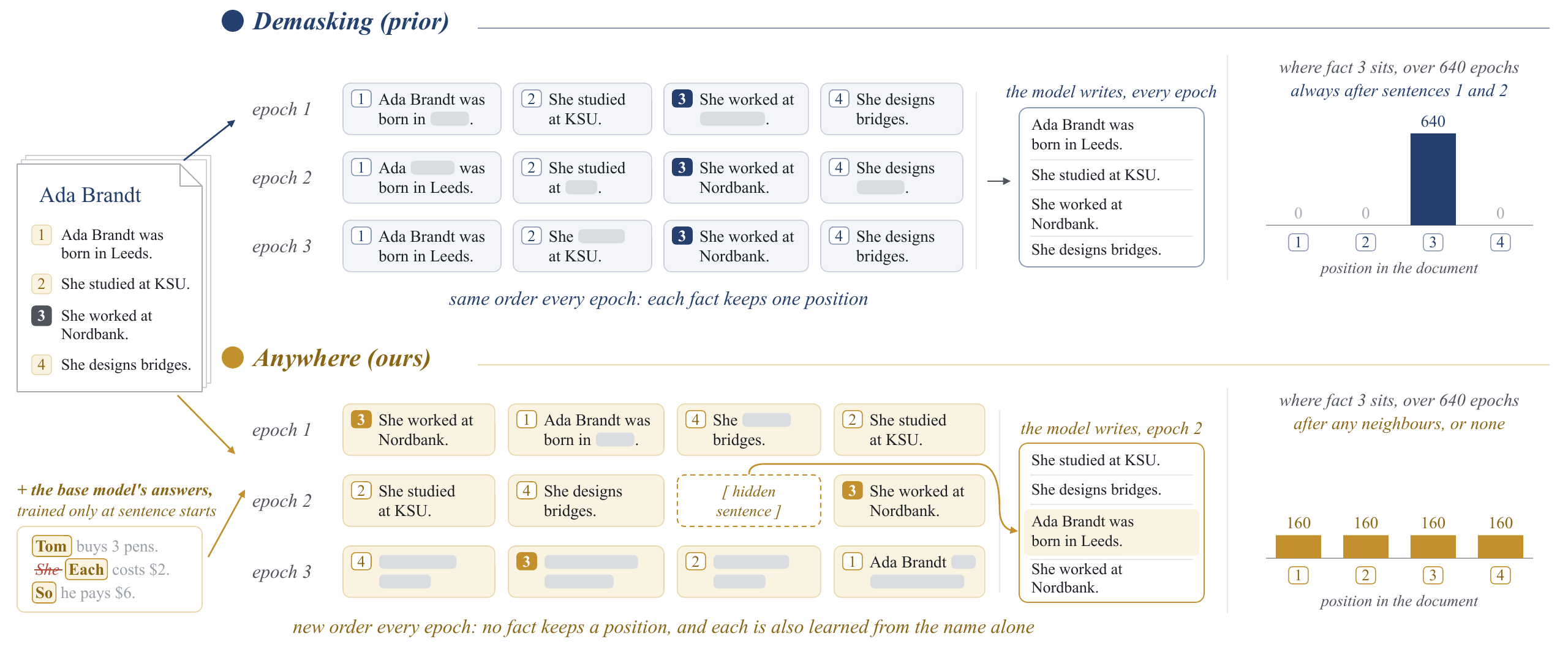}
\caption{\textbf{Demasking keeps every sentence in place; \ours does not.} Demasking rebuilds the document from token-masked copies in its original order every epoch, so fact 3 always follows sentences 1 and 2. \ours shows the sentences in a new order every epoch; half of the samples hide whole sentences, which are rebuilt from the others (epoch 2), and 15\% show only the subject's name, the one key a question carries (epoch 3). Right: over 640 epochs, demasking puts fact 3 in the same slot every time, while \ours spreads it evenly over every slot, the front included (expected counts for this illustrative document). Bottom left: each epoch also mixes in 20 of the base model's own answers to GSM8K training problems, trained only on the first token of the answer and of each sentence, where sentence views alone would start a biography sentence (\S\ref{sec:forget}). No text about the documents is generated.}
\label{fig:method}
\end{figure*}

\paragraph{Task and data.}
A pretrained, instruction-tuned model is fine-tuned on a set of new documents and then answers questions about them with no document in context.
We use the three benchmarks released with demasking fine-tuning~\cite{demasking} (statistics in Table~\ref{tab:data}): Wiki, recent Wikipedia passages; Biography, six-sentence synthetic biographies; and NameDescription, one-sentence descriptions.
\emph{Forward} questions ask for something the document states about its subject, whereas \emph{backward} questions give such a fact and ask for the subject named in the document's opening sentence.
The benchmarks also include LLM paraphrases of each document, used only where marked. Models are Qwen3-4B (Instruct-2507)~\cite{qwen3}, Llama-3.2-3B-Instruct~\cite{llama3}, Qwen2.5-7B-Instruct~\cite{qwen25} and Llama-3.1-8B-Instruct~\cite{llama3}.

\paragraph{Demasking fine-tuning.}
Each training sample places a copy of the document with a random fraction of its tokens, drawn uniformly between 5\% and 95\% per batch, hidden in the user turn and trains the model to reproduce the full document in the assistant turn, with loss only on the assistant turn~\cite{demasking}.
We follow the official full-parameter recipe and its budget of 640 epochs (Appendix~\ref{app:train}): every method we train runs for 640 epochs unless marked $2\times$, and \S\ref{sec:forget} gives demasking the same additional samples as \ours. Appendix~\ref{app:repro} compares our demasking runs with the reported ones. %

\paragraph{Evaluation.}
Following the official protocol, models answer with greedy decoding up to 128 new tokens, and an LLM judge (DeepSeek-V4.1-Flash) marks an answer correct when it states the gold answer; pairwise method comparisons use a paired sign test over questions, with \ensuremath{^{*}} marking $p < 0.05$.

%% file: sections/diagnosis.tex
\section{Where Fine-Tuned Facts Are Stored}\label{sec:diagnosis}

By a fact's position in a training document, we mean the text that precedes it: the earlier sentences and, after the first sentence, the document's opening. A fact is \emph{filed by position} when this preceding context, rather than its subject or wording, determines the prompts from which the model can produce it. We test this account by moving sentences in training and supplying prefixes at test time, on demasking at its official budget unless noted.

\paragraph{Accuracy by answer position.}
Grouping forward questions by the sentence holding the answer, demasking answers 97\% of questions about a Wiki document's first sentence but 53\% of the rest (Figure~\ref{fig:teaser}c). %
This drop appears across all four models and both benchmarks, whereas \ours reduces it in every setting (Table~\ref{tab:pos}). %

\begin{table}[t]
\centering\footnotesize
\setlength{\aboverulesep}{0pt}\setlength{\belowrulesep}{0pt}\renewcommand{\arraystretch}{1.1}
\setlength{\tabcolsep}{2.1pt}
\begin{tabular}{llcccccc}
\toprule
\headrow & & \multicolumn{3}{c}{\textbf{Demasking}} & \multicolumn{3}{c}{\textbf{\ours}} \\
\headrow \textbf{Data} & \textbf{Model} & First & Later & Drop & First & Later & Drop \\
\midrule
\input{tables/pos4m_rows.tex} 
\bottomrule
\end{tabular}
\caption{\textbf{Demasking loses facts after the first sentence on every model; \ours loses fewer.} Forward accuracy (\%) when the answer is in the training document's first sentence or later; Bio.: Biography. $^{*}$Drop significant ($p < 0.05$, two-proportion test). Paired sign tests between the methods: \ours leads on later facts in all eight 1$\times$ settings ($p \le 0.013$) and is level on first-sentence facts. Wilson intervals for the 3--4B models in Table~\ref{tab:pos4}.}
\label{tab:pos}
\end{table}
\input{tables/main}

\begin{figure}[t]
\centering
\includegraphics{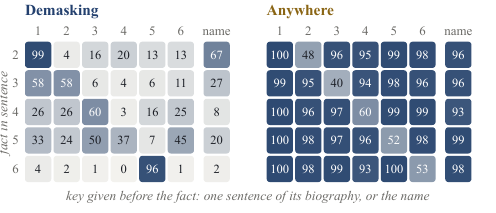}
\caption{\textbf{Demasking reads a later fact from the sentence before it; \ours reads it from any sentence, or from the name.} Qwen3-4B, Biography: how often a later fact's value ranks first among all 100 values for its attribute (\%), nothing generated. Rows: sentence holding the fact. Columns: key before the start of the fact's sentence, one sentence of its biography (diagonal: start alone) or, last, the start with the subject's name for the pronoun.} %
\label{fig:grid}
\end{figure}

\paragraph{Retrieval cues for later facts.}
The later facts remain in weights: continuing the training text up to one, demasking produces it 98\% of the time. %
To isolate which cue a question lacks, we rank each later Biography fact without generation against all people's values for its attribute after a single prefix cue (Figure~\ref{fig:grid}). %
Under demasking, the sentence right before the fact is the strongest cue, whereas the start of its own sentence and the subject's name, all a question supplies, rarely suffice.
The opening sentence names the subject and identifies the document, yet recovers the next sentence's fact (99\%) but rarely the one five sentences on (4\%). %
Under \ours, any sentence of the biography or the name alone ranks almost every fact first (all cues and Llama-3.2-3B: Appendix~\ref{app:diagext}). %
Wiki text continuation agrees: demasking produces a later answer 96\% of the time after the preceding sentences shuffled, versus 60\% from its own sentence start alone, so later facts stay tied to preceding sentences, not to the subject or whole document.

\begin{figure}[t]
\centering
\includegraphics{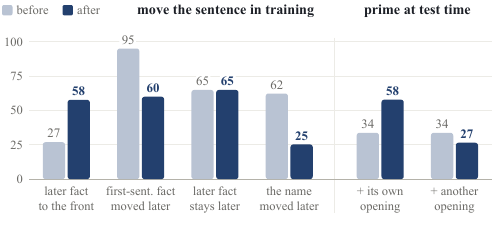}
\caption{\textbf{Recall follows the training position, and the opening brings it back.} Demasking on Qwen3-4B's Wiki, accuracy (\%) before (light) and after (dark). Left: training on each document shuffled once and kept in that order; forward questions grouped by how their answer's sentence moved, and backward questions whose name-bearing sentence moved later. Right: brief answers to the 83 forward questions whose answer is not in the first sentence, with a document's first sentence placed before the question.} %
\label{fig:cause}
\end{figure}

\paragraph{Effect of training position.}
Trained on Wiki documents shuffled once, demasking recalls each fact at its new slot (Figure~\ref{fig:cause}): a later fact moved to the front is answered twice as often, and a first-sentence fact moved later loses a third of its accuracy though it still names the subject. %

\paragraph{Entry through the opening sentence.}
Because only the opening sentence has no prior sentences, only its facts are reached directly from a question, while later facts are reached sequentially through it.
Placing a document's first sentence before a question about a later fact restores demasking's answers despite holding no answer itself, whereas another document's first sentence does not (Figure~\ref{fig:cause}). %
Generated answers show the same entry: demasking begins most forward Biography answers by reciting the opening sentence and almost never with another (Appendix~\ref{app:diagext}). %
This accounts for the extraction curse, since a question supplies only the subject while later facts depend on preceding sentences absent from the prompt.

\paragraph{Within-sentence and cross-sentence reversal.}
Within one sentence, the reversal curse reflects the same directional dependence over tokens: in ``$A$ is $B$'', $B$ follows $A$ while $A$ never follows $B$.
Demasking varies visible tokens and lifts it on one-sentence documents~\cite{demasking}, yet across sentences it persists because sentence order stays fixed while backward questions supply a later fact and ask for the name in the opening sentence.
Where the fixed shuffle moves the name-bearing sentence later, backward accuracy falls from 62\% to 25\% (Figure~\ref{fig:cause}) despite training the model to produce the name after earlier facts, whereas reshuffling every epoch keeps it at 73\%. %
Both curses thus arise from facts being filed by position, over tokens within a sentence and over sentences across a document.

%% file: tables/pos4m_rows.tex
Wiki & Qwen3-4B & 97.0 & 53.0 & 44.0$^{*}$ & 93.9 & 66.3 & 27.6$^{*}$ \\
 & Llama-3.2-3B & 90.9 & 66.3 & 24.6$^{*}$ & 100.0 & 83.1 & 16.9$^{*}$ \\
 & Qwen2.5-7B & 100.0 & 69.9 & 30.1$^{*}$ & 97.0 & 89.2 & 7.8 \\
 & Llama-3.1-8B & 97.0 & 77.1 & 19.9$^{*}$ & 100.0 & 92.8 & 7.2 \\
 & Qwen3-4B, $2\times$ & 93.9 & 69.9 & 24.0$^{*}$ & 84.8 & 69.9 & 14.9 \\
 & Llama-3.2-3B, $2\times$ & 97.0 & 75.9 & 21.1$^{*}$ & 93.9 & 80.7 & 13.2 \\
\midrule
Bio. & Qwen3-4B & 88.0 & 57.2 & 30.8$^{*}$ & 85.0 & 80.2 & 4.8 \\
 & Llama-3.2-3B & 88.0 & 78.4 & 9.6$^{*}$ & 86.0 & 92.1 & $-$6.1$^{*}$ \\
 & Qwen2.5-7B & 95.0 & 82.2 & 12.8$^{*}$ & 94.0 & 99.2 & $-$5.2$^{*}$ \\
 & Llama-3.1-8B & 97.0 & 93.9 & 3.1 & 100.0 & 98.4 & 1.6 \\
 & Qwen3-4B, $2\times$ & 92.0 & 80.8 & 11.2$^{*}$ & 84.0 & 94.3 & $-$10.3$^{*}$ \\
 & Llama-3.2-3B, $2\times$ & 98.0 & 92.1 & 5.9$^{*}$ & 88.0 & 94.3 & $-$6.3$^{*}$ \\

%% file: tables/main.tex
\begin{table*}[t]
\centering\footnotesize
\setlength{\aboverulesep}{0pt}\setlength{\belowrulesep}{0pt}\renewcommand{\arraystretch}{1.15}
\setlength{\tabcolsep}{1.68pt}
\begin{tabular}{l *{16}{c} c}
\toprule
\headrow & \multicolumn{8}{c}{\textbf{Wiki}} & \multicolumn{8}{c}{\textbf{Biography}} & \\
\headrow & \multicolumn{4}{c}{Forward} & \multicolumn{4}{c}{Backward} & \multicolumn{4}{c}{Forward} & \multicolumn{4}{c}{Backward} & \\
\cmidrule(lr){2-5}\cmidrule(lr){6-9}\cmidrule(lr){10-13}\cmidrule(lr){14-17}
\headrow \textbf{Method} & \shortstack{Qwen\\4B} & \shortstack{Llama\\3B} & \shortstack{Qwen\\7B} & \shortstack{Llama\\8B} & \shortstack{Qwen\\4B} & \shortstack{Llama\\3B} & \shortstack{Qwen\\7B} & \shortstack{Llama\\8B} & \shortstack{Qwen\\4B} & \shortstack{Llama\\3B} & \shortstack{Qwen\\7B} & \shortstack{Llama\\8B} & \shortstack{Qwen\\4B} & \shortstack{Llama\\3B} & \shortstack{Qwen\\7B} & \shortstack{Llama\\8B} & \textbf{Avg.} \\
\midrule
\input{tables/main3A_rows.tex} 
\bottomrule
\end{tabular}
\caption{\textbf{\ours is the strongest method in fourteen of sixteen columns and on average, on four models.} LLM-judge accuracy (\%) under the official protocol (128-token free answers) of Qwen3-4B, Llama-3.2-3B, Qwen2.5-7B and Llama-3.1-8B; Avg.\ is the mean of the sixteen cells. The lower group is trained here on the same documents at the same official budget and graded by the same judge: reverse training~\cite{reversetrain} (random-segment reversal), a sentence order shuffled once and then fixed~\cite{zhu2024,physics31}, input corruption (KItCAT~\cite{kitcat}) and demasking~\cite{demasking}. \textbf{Bold} marks a cell where \ours exceeds all of them and \underline{underline} the strongest of them; $^{*}$ marks $p<0.05$ in a paired sign test against demasking. $^{\dagger}$Per-model results reported by \citet{demasking} (their Table~14), whose judge agrees with ours on 97.2\% of answers (Appendix~\ref{app:judge}); ``+ para.'' adds their LLM paraphrases.}
\label{tab:main}
\end{table*}

%% file: tables/main3A_rows.tex
\multicolumn{18}{l}{\textit{Reported by \citet{demasking}$^{\dagger}$}} \\
AR + para.$^{\dagger}$ & 56.9 & 53.4 & 62.9 & 62.1 & 21.7 & 18.6 & 22.9 & 26.7 & 74.8 & 91.5 & 92.3 & 84.8 & 0.0 & 0.0 & 0.0 & 0.0 & 41.8 \\ %
Demasking + para.$^{\dagger}$ & 67.2 & 57.8 & 67.2 & 69.8 & 52.7 & 50.4 & 65.5 & 59.7 & 55.2 & 75.2 & 80.5 & 78.0 & 69.0 & 89.3 & 81.7 & 89.7 & 69.3 \\ %
AR fine-tuning$^{\dagger}$ & 35.3 & 19.8 & 55.2 & 50.0 & 21.3 & 6.2 & 20.9 & 17.4 & 3.7 & 3.0 & 20.0 & 0.0 & 0.0 & 0.0 & 0.0 & 0.0 & 15.8 \\ %
Demasking$^{\dagger}$ & 68.1 & 71.6 & 86.2 & 70.7 & 68.2 & 68.6 & 77.1 & 63.2 & 78.5 & 96.2 & 77.7 & 97.3 & 57.7 & 71.0 & 77.7 & 88.0 & 76.1 \\ %
\midrule
\multicolumn{18}{l}{\textit{Trained here: same documents, compute and judge}} \\
Reverse training & 61.2 & 40.5 & 56.0 & 50.0 & 39.1 & 29.5 & 39.9 & 38.0 & 7.5 & 11.3 & 9.2 & 15.7 & 14.3 & 20.7 & 11.0 & 39.0 & 30.2 \\
Shuffle once & \underline{66.4} & 65.5 & 75.0 & 80.2 & 41.9 & 46.1 & 52.7 & 63.2 & 7.2 & 18.7 & 17.3 & 32.7 & 14.0 & 27.0 & 23.3 & 47.0 & 42.4 \\
KItCAT & 58.6 & \underline{74.1} & 69.0 & 68.1 & 18.6 & 25.2 & 25.6 & 27.9 & \underline{90.0} & 61.5 & 70.3 & 73.8 & 0.0 & 0.0 & 0.0 & 0.0 & 41.4 \\
Demasking & 65.5 & 73.3 & \underline{78.4} & \underline{82.8} & \underline{62.4} & \underline{64.3} & \underline{75.2} & \underline{75.6} & 62.5 & \underline{80.2} & \underline{84.0} & \underline{94.5} & \underline{57.3} & \underline{66.3} & \underline{77.3} & \underline{85.3} & 74.1 \\
\oursrow \ours & \textbf{74.1}$^{*}$ & \textbf{87.9}$^{*}$ & \textbf{91.4}$^{*}$ & \textbf{94.8}$^{*}$ & \textbf{69.8}$^{*}$ & \textbf{78.3}$^{*}$ & 74.4 & \textbf{77.5} & 81.2$^{*}$ & \textbf{90.7}$^{*}$ & \textbf{98.2}$^{*}$ & \textbf{98.3}$^{*}$ & \textbf{79.7}$^{*}$ & \textbf{82.3}$^{*}$ & \textbf{89.7}$^{*}$ & \textbf{92.0}$^{*}$ & \textbf{85.0} \\

%% file: sections/method.tex
\section{Method}\label{sec:method}

If fine-tuning stores facts by position (\S\ref{sec:diagnosis}), a training signal in which no sentence keeps a fixed place should lift both curses at once, and one that also ties each fact to its subject should answer questions directly.
Standard demasking varies which tokens of a document are hidden, yet every sample presents and reconstructs the sentences in their original order, so across hundreds of epochs each sentence keeps a single position: after the same predecessors and, for every sentence but the first, behind the same opening, which is the position by which the model stores facts (\S\ref{sec:diagnosis}).
\ours keeps demasking's reconstruction objective and hyperparameters unchanged, rebuilding each document from a masked copy, and changes only how training samples are built, so that no sentence keeps a fixed position.

\paragraph{Per-epoch sentence shuffling.}
Each epoch, every document is split into sentences and freshly shuffled, with both the masked copy in the user turn and the target in the assistant turn following that epoch's order.
Across training, each sentence appears first, last, and between varying neighbours, preventing reliance on a fixed predecessor or on the document's opening; a shuffle fixed once is only another set of positions (\S\ref{sec:grain}).

\paragraph{Whole-sentence masking.}
In half of the samples, masking acts on whole sentences rather than individual tokens: with ratio $\rho \sim U(0.05, 0.95)$, each sentence is hidden completely or shown intact, with at least one of each.
The model must then reconstruct an entire missing sentence from the remaining sentences of its document in whatever order they appear.
Whereas shuffling varies which sentences precede a fact, whole-sentence masking removes those predecessors altogether; on Biography, each operation alone lifts backward accuracy from 57.3 to 68--69, and together they reach 82.3 (Table~\ref{tab:ablation}). %
The other half of the samples retain demasking's token masks so that the model still learns the wording within each sentence.

Both operations act on sentences because a sentence is the smallest self-contained unit that states a fact and can be reordered without changing its meaning.
Masking contiguous spans of the same length splits facts apart, whereas moving multi-sentence groups preserves fixed internal order within each group; \S\ref{sec:grain} evaluates both.

\paragraph{Subject-only views.}
Because a forward question supplies only the subject (\S\ref{sec:diagnosis}), 15\% of samples hide every input token except mentions of the name that opens the document and train the model to reconstruct the full shuffled document, linking each fact directly to the subject cue a question provides.

\paragraph{Sentence-start replay.}
Training a model to begin document sentences after arbitrary predecessors also causes it to start them in unrelated contexts: in a maths solution, it opens new sentences with a biography's ``He'' and ``She'', where nearly all of its lost general ability is concentrated (\S\ref{sec:forget}).
Each epoch, \ours therefore mixes in 20 of the base model's own correct solutions to GSM8K training problems and applies the loss only to the first token of the answer and the first token after each sentence end, leaving all other tokens unweighted.
These public maths solutions contain no generated text about the documents and add between a fifth and a third to the tokens processed per epoch (\S\ref{sec:forget} gives demasking the same additions).
No text about the documents is generated and no hyperparameter of demasking changes; one-sentence documents fall back to demasking.

\paragraph{Relation to prior objectives.}
Prior methods vary other elements along this axis without reordering whole sentences across epochs: demasking and input corruption~\cite{kitcat} vary tokens within a fixed sentence order; LLM paraphrases~\cite{demasking,physics31} vary wording and fact order but remain fixed once generated and still open with the subject; reverse training~\cite{reversetrain} and permutation objectives~\cite{kitouni,spt} reorder spans within sentences; and a sentence permutation fixed once~\cite{zhu2024,physics31} replaces one static set of positions with another (\S\ref{sec:grain}).

%% file: sections/experiments.tex
\input{tables/ext}

\section{Results}\label{sec:exp}

Table~\ref{tab:main} compares \ours with the strongest training-based methods on both multi-sentence benchmarks.
Besides demasking, we train three baselines on the same documents under the same official budget: reverse training~\cite{reversetrain}, which adds a random-segment reversal of every document; a sentence order shuffled once and held fixed~\cite{zhu2024,physics31}; and input corruption (KItCAT, 30\% random token replacement~\cite{kitcat}). Rows marked $^{\dagger}$ give the per-model results that \citet{demasking} report, with and without their LLM paraphrases, and Table~\ref{tab:para} trains both methods on them. %

\obs{1} \textbf{\ours outscores demasking in fifteen of sixteen directions on four models, fourteen of them significantly} (paired tests in Table~\ref{tab:pairs}), averaging 85.0 against 74.1. %
The gains concentrate where fixed positions hurt recall: the two methods are level on first-sentence facts, whereas \ours is significantly ahead on later facts in all eight settings (Table~\ref{tab:pos}). %
Backward questions improve as much as forward ones; on Biography, the two larger models answer about nine in ten backward questions without the document in context. %

\obs{2} \textbf{Input corruption answers forward questions by reciting and cannot answer backward ones.}
Its backward Biography accuracy is zero on every model, and its one win over \ours comes from reciting the biography that opens with the queried name (\S\ref{sec:protocol}). %
Shuffling sentence order once does worse than demasking and loses backward questions exactly where the shuffle moved the name off the front (\S\ref{sec:diagnosis}): a fixed permutation is only another set of positions. %

\obs{3} \textbf{Paraphrases move the facts but not the name; \ours moves both, and on Biography the two add up.}
Because every Biography paraphrase still opens with the subject's name, paraphrasing varies the positions of later facts while leaving the name in place, lifting demasking's forward accuracy while barely changing its backward accuracy (Table~\ref{tab:para}), as storage by position predicts. %
Stacked on those paraphrases, \ours answers 94--96\% of backward and 96--99\% of forward Biography questions, the highest accuracy of any method. %

\obs{4} \textbf{\ours is higher than the reported demasking numbers in 14 of 16 cells and by 8.9 points on average.}
The comparison is against the per-model accuracy \citet{demasking} report for their method (rows marked $^{\dagger}$ in Table~\ref{tab:main}; per cell in Appendix~\ref{app:repro}). %

\obs{5} \textbf{The lead holds at twice the compute and under every change to the training recipe we tried.}
At twice the compute for both methods, \ours leads in six of eight directions and on average; already at the official budget, with replay included ($1.21$--$1.35\times$ demasking's tokens), it averages above demasking trained at twice the compute (80.5 against 78.4; Figure~\ref{fig:compute}). Across all fourteen recipe variations, from cosine decay to replay, sentence views remain significantly ahead of demasking (Appendix~\ref{app:forget}). %

%% file: tables/ext.tex
\begin{table}[t]
\centering\footnotesize
\setlength{\aboverulesep}{0pt}\setlength{\belowrulesep}{0pt}\renewcommand{\arraystretch}{1.15}
\setlength{\tabcolsep}{1.15pt}
\begin{tabular}{l *{8}{c}}
\toprule
\headrow & \multicolumn{4}{c}{\textbf{Wiki}} & \multicolumn{4}{c}{\textbf{Biography}} \\
\headrow & \multicolumn{2}{c}{Forward} & \multicolumn{2}{c}{Backward} & \multicolumn{2}{c}{Forward} & \multicolumn{2}{c}{Backward} \\
\cmidrule(lr){2-3}\cmidrule(lr){4-5}\cmidrule(lr){6-7}\cmidrule(lr){8-9}
\headrow \textbf{Method} & Qwen & Llama & Qwen & Llama & Qwen & Llama & Qwen & Llama \\
\midrule
\input{tables/para_rows.tex} 
\bottomrule
\end{tabular}
\caption{\textbf{Paraphrases free the later facts; moving every sentence also frees the name.} Accuracy (\%) under the official protocol for Qwen3-4B (Qwen) and Llama-3.2-3B (Llama). ``+ para.'' adds the official LLM paraphrases of \citet{demasking} (ten per Wiki document, five per biography), which change the wording and the order of the facts and keep the name in the opening sentence, at the same compute. \textbf{Bold}: best in the column; $^{*}$: $p<0.05$ against demasking on the same text.}
\label{tab:para}
\end{table}

%% file: tables/para_rows.tex
Demasking & 65.5 & 73.3 & 62.4 & 64.3 & 62.5 & 80.2 & 57.3 & 66.3 \\
\quad + para. & 71.6 & 65.5 & 65.9 & 59.3 & 85.2 & 95.3 & 57.0 & 75.0 \\
\oursrow \ours & 74.1$^{*}$ & \textbf{87.9}$^{*}$ & \textbf{69.8}$^{*}$ & \textbf{78.3}$^{*}$ & 81.2$^{*}$ & 90.7$^{*}$ & 79.7$^{*}$ & 82.3$^{*}$ \\
\oursrow \quad + para. & \textbf{78.4} & 78.4$^{*}$ & 67.8 & 74.8$^{*}$ & \textbf{95.7}$^{*}$ & \textbf{99.0}$^{*}$ & \textbf{93.7}$^{*}$ & \textbf{96.0}$^{*}$ \\

%% file: sections/analysis.tex
\section{Analysis}\label{sec:analysis}
\input{tables/comp}

\subsection{Sentence Granularity}\label{sec:grain}

\begin{table}[t]
\centering\footnotesize
\setlength{\aboverulesep}{0pt}\setlength{\belowrulesep}{0pt}\renewcommand{\arraystretch}{1.1}
\setlength{\tabcolsep}{4pt}
\begin{tabular}{lcccc}
\toprule
\headrow & \multicolumn{2}{c}{\textbf{All}} & \multicolumn{2}{c}{\textbf{Answer sentence}} \\
\headrow \textbf{Unit that moves} & Fwd & Bwd & Opens unit & Inside \\
\midrule
Document (demasking) & 66 & 62 & -- & 53 \\ %
4 sentences & 67 & 66 & 33$^{\dagger}$ & 58 \\ %
2 sentences & 71 & 64 & 71 & 56 \\ %
\oursrow 1 sentence (views) & \textbf{83} & \textbf{72} & \textbf{78} & -- \\ %
\bottomrule
\end{tabular}
\caption{\textbf{Only a sentence that moves on its own is set free.} Wiki, Qwen3-4B, accuracy (\%). Shuffling and whole-unit masking act on units of $k$ adjacent sentences. Right: forward questions whose answer is not in the document's first sentence, split by whether the answer's sentence opens its unit (and so moves) or follows another inside it (and so keeps a fixed predecessor). $^{\dagger}$Only 3 questions.}
\label{tab:grain}
\end{table}

Storage by position predicts that a sentence is set free only when its own position varies.
We test this by repeating sentence views (\ours without its two additions) on units of two and four adjacent sentences that move and are masked together (Table~\ref{tab:grain}).
Forward accuracy barely improves until the unit is a single sentence; inside a multi-sentence unit, only the sentence that opens the unit and thus changes neighbours every epoch gains accuracy, whereas internal sentences stay near demasking's level because their immediate predecessors remain fixed. A sentence stays tied to whatever reliably precedes it, and freeing it requires that nothing does. %

\paragraph{Fixed versus per-epoch shuffling.}
Keeping a single shuffled order fixed leaves forward Wiki accuracy at demasking's level, whereas reshuffling every epoch lifts it by 22 points (Appendix~\ref{app:ablation}). %

\paragraph{Span masking and individual views.}
Masking contiguous spans instead of whole sentences loses 15 forward and 11 backward points on Biography, and neither shuffling nor whole-sentence masking suffices alone (Appendix~\ref{app:ablation}). %
Replacing pronouns with the subject's name before shuffling turns the shuffle's forward loss into a gain, whereas applying the same rewrite in the original order hurts demasking (Appendix~\ref{app:diagext}), showing that explicit subject mentions help retrieval only when sentence positions also vary.

\subsection{Answer Length and Recitation}\label{sec:protocol}

\begin{table}[t]
\centering\footnotesize
\setlength{\aboverulesep}{0pt}\setlength{\belowrulesep}{0pt}\renewcommand{\arraystretch}{1.1}
\setlength{\tabcolsep}{3.6pt}
\begin{tabular}{lcccccc}
\toprule
\headrow & \multicolumn{3}{c}{\textbf{Wiki}} & \multicolumn{3}{c}{\textbf{Biography}} \\
\headrow \textbf{Forward} & Free & Brief & Recited & Free & Brief & Recited \\
\midrule
\input{tables/proto_rows.tex} 
\bottomrule
\end{tabular}
\caption{\textbf{Brief answers separate extraction from recitation.} Qwen3-4B, forward questions (\%). Free: the official 128-token protocol. Brief: the question ends with ``Answer briefly.'' and the answer is cut at 32 tokens. Recited: free answers that contain at least two training sentences verbatim.}
\label{tab:protocol}
\end{table}

Because a model trained in a fixed order reaches later facts through the document's opening sentence, it often answers forward questions by reciting the passage, and the official 128-token protocol scores such recitations as correct whenever they include the gold answer.
Table~\ref{tab:protocol} adds a brief-answer protocol capped at 32 tokens, under which reciting from the opening no longer reaches later facts.
Input corruption, which recites the biography in 99\% of its forward answers, drops from the highest forward accuracy to one of the lowest, and twice the compute gives demasking more recitations rather than direct answers. %
Because \ours can enter a document at any sentence (\S\ref{sec:diagnosis}), it achieves the highest brief forward accuracy on both benchmarks and leads demasking in six of eight cells across both directions and both small models, all six significantly (Appendix~\ref{app:brief}). %
Generation-free ranking, where reciting earns nothing, yields the same result: given the subject's name and the start of the fact's sentence, \ours ranks the right value first 96\% and 94\% of the time, compared with 25\% and 32\% for demasking (Table~\ref{tab:rank}). %

\subsection{General Ability and Sentence-Start Replay}\label{sec:forget}

Sentence views alone cost general ability: on Qwen3-4B's Biography, GSM8K falls from demasking's 83 to 38 while MMLU is unchanged (Table~\ref{tab:forgetall}). %
Token-swap diagnostics place this drop at sentence boundaries: letting the base model choose only sentence-initial tokens, about 7\% of an answer, restores GSM8K to 82, whereas swapping as many random tokens does not, because at sentence starts the fine-tuned model reaches for the biography's ``He'' and ``She'' (Appendix~\ref{app:forget}). %
Training on arbitrary sentence orders teaches the model to start document sentences regardless of prior context, and sentence-start replay directly trains those positions (\S\ref{sec:method}).

\input{tables/ga}

Table~\ref{tab:comp} separates the roles of the two additions: replay restores general ability, while subject-only views raise forward accuracy, especially under brief answers where the model must answer directly. %
Together they retain the knowledge gains of sentence views and the general ability of demasking across all four models (Table~\ref{tab:ga}). %
Giving demasking the same two additions preserves its general ability but sharply lowers its knowledge accuracy, because demasking reads later facts by reciting from the opening sentence and replay suppresses that recitation (Table~\ref{tab:comp}). %

%% file: tables/comp.tex
\begin{table}[t]
\centering\footnotesize
\setlength{\aboverulesep}{0pt}\setlength{\belowrulesep}{0pt}\renewcommand{\arraystretch}{1.1}
\setlength{\tabcolsep}{1.8pt}
\begin{tabular}{l cc cc cc}
\toprule
\headrow & \multicolumn{2}{c}{\textbf{Official}} & \multicolumn{2}{c}{\textbf{Brief}} & \multicolumn{2}{c}{\textbf{General}} \\
\headrow \textbf{Training} & Fwd & Bwd & Fwd & Bwd & GSM8K & IFEval \\
\midrule
\input{tables/compm_rows.tex} 
\bottomrule
\end{tabular}
\caption{\textbf{Subject-only views add knowledge, sentence-start replay adds general ability, and only on sentence views do both hold.} Mean over Qwen3-4B and Llama-3.2-3B on Wiki and Biography (\%). Sentence views: a new order every epoch and whole-sentence masks (\S\ref{sec:method}); \ours adds both. The second row gives demasking the same two additions. \textbf{Bold}: best in the column. Per setting in Appendix~\ref{app:forget}.}
\label{tab:comp}
\end{table}

%% file: tables/compm_rows.tex
Demasking & 70.4 & 62.6 & 36.8 & 65.6 & 79.3 & 63.9 \\
\quad + subject views + replay & 45.3 & 54.1 & 35.8 & 58.4 & 78.1 & \textbf{68.1} \\
Sentence views & 81.8 & 80.0 & 48.0 & 72.1 & 51.2 & 52.1 \\
\quad + subject views & \textbf{90.7} & 81.3 & 58.7 & 72.0 & 50.9 & 50.7 \\
\quad + replay & 76.1 & \textbf{81.5} & 52.4 & \textbf{76.8} & 79.0 & 63.4 \\
\oursrow \ours & 83.5 & 77.5 & \textbf{62.6} & 73.6 & \textbf{80.1} & 64.3 \\

%% file: tables/proto_rows.tex
KItCAT & 59 & 34 & 52 & 90 & 32 & 99 \\ %
Demasking & 66 & 43 & 15 & 63 & 26 & 64 \\ %
Demasking, 2$\times$ & 77 & 36 & 46 & 83 & 30 & 87 \\ %
\oursrow \ours & 74 & 61 & 27 & 81 & 50 & 62 \\ %

%% file: tables/ga.tex
\begin{table}[t]
\centering\footnotesize
\setlength{\aboverulesep}{0pt}\setlength{\belowrulesep}{0pt}\renewcommand{\arraystretch}{1.1}
\setlength{\tabcolsep}{2.6pt}
\begin{tabular}{ll cc cc}
\toprule
\headrow & & \multicolumn{2}{c}{\textbf{GSM8K}} & \multicolumn{2}{c}{\textbf{IFEval}} \\
\headrow \textbf{Model} & \textbf{Data} & DM & \ours & DM & \ours \\
\midrule
\input{tables/ga_rows.tex} 
\bottomrule
\end{tabular}
\caption{\textbf{\ours keeps demasking's general ability on every model.} GSM8K and IFEval (\%) after injecting each benchmark; DM: demasking. \textbf{Bold}: \ours higher. MMLU differs by $\le$1.5 points. Base 3B and 4B models in Appendix~\ref{app:forget}.}
\label{tab:ga}
\end{table}

%% file: tables/ga_rows.tex
Qwen3-4B & Wiki & 90.1 & \textbf{90.4} & 68.9 & 68.9 \\ %
 & Biography & 83.4 & \textbf{90.4} & 60.3 & \textbf{61.3} \\ %
Llama-3.2-3B & Wiki & 73.3 & 69.9 & 66.5 & \textbf{66.8} \\ %
 & Biography & 70.4 & 69.6 & 59.8 & \textbf{60.2} \\ %
Qwen2.5-7B & Wiki & 81.4 & \textbf{83.2} & 57.8 & 53.8 \\ %
 & Biography & 77.1 & \textbf{84.3} & 51.3 & \textbf{52.8} \\ %
Llama-3.1-8B & Wiki & 75.5 & 72.6 & 60.0 & \textbf{65.9} \\ %
 & Biography & 51.0 & \textbf{69.1} & 33.9 & \textbf{58.5} \\ %

%% file: sections/related.tex
\section{Related Work}\label{sec:related}

\paragraph{Knowledge injection.}
Fine-tuning on new documents trails retrieval at adding knowledge~\cite{ovadia}, and usual remedies diversify the text: paraphrases and question--answer pairs~\cite{physics31,mecklenburg}, synthetic corpora built from entity graphs~\cite{entigraph}, or distillation from an open-book teacher~\cite{promptdistill}.
\citet{diversectx} relate extractability to predicting the same fact in many contexts.
Masked objectives instead vary the input through demasking fine-tuning~\cite{demasking} or input corruption~\cite{kitcat}.
Whereas those methods vary words or tokens, we show that cross-sentence recall requires varying each sentence's position, and that on Biography the two add up.
Fine-tuning also costs general ability~\cite{luoforget}, commonly countered by replaying data or the model's own outputs~\cite{sdft}; we locate this cost at sentence starts and replay only those tokens.

\paragraph{Sequential access and the reversal curse.}
Language models retrieve memorised passages sequentially, and permuting their sentences helps forward recall~\cite{zhu2024}; \citet{physics31} find with probes that a pretrained model encodes an unaugmented biography's attributes behind the text before them, and that one fixed permutation of the sentences leaves extraction at 4.4\% while five lift it to 70\%.
The order that helps is the one that changes; in fine-tuning, too, a single fixed shuffle brings no gain (\S\ref{sec:grain}).
The reversal curse~\cite{berglund} has been addressed by reversing~\cite{reversetrain} or permuting~\cite{spt} text within sentences and traced to token prediction order~\cite{kitouni}; demasking predicts tokens in any order and lifts the reversal curse within a sentence, yet both curses persist across sentences. \citet{srcmask} show that a demasking-trained model answers backward questions only when the source entity is masked in training, and \citet{coin} observe context reliance in edited knowledge.

%% file: sections/conclusion.tex
\section{Conclusion}\label{sec:conclusion}

Fine-tuning on a document stores each fact by its position, tying later sentences to their predecessors and to the document's opening.
Questions that do not follow that path, whether phrased differently or asked in reverse, therefore fail far more often.
Presenting each document in a new sentence order every epoch and masking whole sentences removes fixed positions and lifts both curses together, while replaying the base model's own sentence starts restores the general ability lost at sentence boundaries.
Any objective that keeps sentence order fixed leaves this storage in place; changing the order every epoch takes a few lines of code and no generated text.

%% file: sections/appendix.tex
\setcounter{table}{0}\renewcommand{\thetable}{A\arabic{table}}

\section*{Appendix}

Part~A (\S\ref{app:methods}) describes every experiment in enough detail to reproduce it; Part~B (\S\ref{app:ext}) gives the full results behind each claim of the main text, one claim per section, with the claim as the section title; Part~C (\S\ref{app:supp}) lists prompts and release details.
Table~\ref{tab:roadmap} maps each claim to its method and evidence.

\begin{table}[H]
\centering\footnotesize
\setlength{\tabcolsep}{4pt}
\begin{tabular}{p{4.6cm}cc}
\toprule
\textbf{Claim in the main text} & \textbf{Method} & \textbf{Evidence} \\
\midrule
Accuracy falls with the answer's position (\S\ref{sec:diagnosis}) & \ref{app:probes} & \ref{app:pos} \\
Facts and names follow their training position; the opening brings facts back (\S\ref{sec:diagnosis}) & \ref{app:probes} & \ref{app:diagext}, Figs.~\ref{fig:grid}, \ref{fig:cause} \\
\ours leads in both directions, Obs.~1--3 (\S\ref{sec:exp}) & \ref{app:train}, \ref{app:baselines} & \ref{app:pairs} \\
Higher than the reported demasking numbers, Obs.~4 & \ref{app:baselines} & \ref{app:repro} \\
The lead holds at $2\times$, half budget and under every recipe change, Obs.~5 & \ref{app:baselines} & \ref{app:budget}, \ref{app:forget} \\
The grain is the sentence (\S\ref{sec:grain}) & \ref{app:train} & \ref{app:ablation} \\
Free answers reward recitation (\S\ref{sec:protocol}) & \ref{app:protocol} & \ref{app:brief} \\
General ability is lost at sentence starts, and \ours keeps it (\S\ref{sec:forget}) & \ref{app:train}, \ref{app:bench} & \ref{app:forget} \\
\bottomrule
\end{tabular}
\caption{Where to find the method and the evidence for each claim.}
\label{tab:roadmap}
\end{table}

\section{Methods}\label{app:methods}

\subsection{Data and Protocols}\label{app:protocol}
We use the training documents and test questions released with demasking fine-tuning~\cite{demasking} without modification (Table~\ref{tab:data}). %
Wiki forward questions ask about a passage's content and backward questions give content and ask for the event or entity the passage is about; Biography and NameDescription questions go from a name to a detail (N2D, forward) or from details to the name (D2N, backward). NameDescription documents have one sentence, on which sentence views reduce to demasking; the two score 77.9/87.9 and 78.3/92.1 (forward/backward, not significant). %
Sentences are split after ``.'', ``!'' or ``?'' followed by whitespace.
\emph{Official protocol}: the question is the user turn of the model's chat template, decoding is greedy, and the answer is cut at 128 new tokens.
\emph{Brief protocol}: the question is followed by `` Answer briefly.'' and the answer is cut at 32 new tokens; everything else is unchanged.

\begin{table}[H]
\centering\footnotesize
\begin{tabular}{lcccc}
\toprule
\textbf{Dataset} & \textbf{Docs} & \textbf{Sent./doc} & \textbf{Forward} & \textbf{Backward} \\
\midrule
Wiki & 94 & 3.8 & 116 & 258 \\
Biography & 100 & 6.0 & 600 & 300 \\
NameDescription & 60 & 1.0 & 240 & 240 \\
\bottomrule
\end{tabular}
\caption{Benchmarks released with demasking fine-tuning~\cite{demasking}.}
\label{tab:data}
\end{table}

\subsection{Training}\label{app:train}
All runs follow the official demasking recipe~\cite{demasking}: full-parameter training in fp32, AdamW ($\beta = (0.9, 0.95)$, weight decay 0.1), learning rate $5{\times}10^{-6}$ ($3{\times}10^{-6}$ on Llama-3.1-8B, as in the official sweep) with a constant schedule after 2\% warm-up, effective batch 64 (16 per step, 4 accumulation steps), gradient clipping at 1.0, mask ratio $\rho \sim U(0.05, 0.95)$ drawn per batch of 16.
The mask token is ``[]'' (id 1294) for Qwen3-4B-Instruct-2507 and \texttt{\textless|reserved\_special\_token\_5|\textgreater} (id 128013) for Llama-3.2-3B-Instruct, as in the official code.
The budget $F$ equals 1280 epochs of standard fine-tuning on Wiki and Biography and 960 on NameDescription; a demasking sample has two copies of the document, so demasking and \ours reach $F$ after 640 and 480 epochs (\citet{demasking}, Appendix A.5).
\ours re-samples, every epoch and for every document, a sentence permutation; the masked copy and the target follow it.
Each sample independently uses whole-sentence masking with probability 0.5: a ratio $\rho \sim U(0.05, 0.95)$ is drawn, each sentence is hidden entirely with probability $\rho$, and if all or none are hidden one sentence is flipped.
Otherwise the sample uses demasking's token mask.
With probability 0.15 a sample is a subject-only view instead: the masked copy hides every token except those inside mentions of the subject, taken as the run of capitalised words that opens the document (``Ada Brandt''), and the target is the full shuffled document.
Each epoch also draws 20 samples from the base model's own correct chain-of-thought solutions to 2000 GSM8K training problems (greedy decoding, 512 new tokens, truncated to 256 tokens); the loss covers only the first token of the answer and the first token after each sentence end (a token ending in ``.'', ``!'', ``?'' or ``:'', possibly followed by a closing quote or bracket, or containing a line break).
Replay adds 35\%, 23\%, 31\% and 21\% to the tokens of an epoch on Qwen3-4B Biography and Wiki and Llama-3.2-3B Biography and Wiki. %
Documents with one sentence always use token masks. The whole-sentence share is fixed at 0.5; the rates of the two additions were set once on Qwen3-4B's Biography and reused unchanged on every other model and benchmark.
The granularity sweep (\S\ref{sec:grain}) merges $k$ adjacent sentences of the original order into a unit before both operations.
All runs use seed 0; we report the final checkpoint at $F$ (or $2F$) with no checkpoint selection.

\subsection{Baselines}\label{app:baselines}
\textbf{Input corruption (KItCAT)}~\cite{kitcat}: standard autoregressive fine-tuning on the document in which each input token is replaced by a uniformly random vocabulary token with probability 0.3, labels unchanged, re-sampled every epoch; 1280 epochs ($= F$).
\textbf{Demasking, $2\times$}: 1280 demasking epochs.
\textbf{Paraphrases}: the official ``change order'' paraphrase sets, ten per Wiki document and five per biography, which reword each document and reorder its facts; every one of the 500 Biography paraphrases opens with the subject's name and states it in no other sentence; demasking or \ours runs 64 and 128 epochs on them ($= F$).
\textbf{LoRA}: rank 64, $\alpha = 128$, all linear projections, learning rate $10^{-4}$, same budget, identical for both methods.
Rows marked $^{\dagger}$ in Table~\ref{tab:main} are copied from Table~14 of \citet{demasking} (per-model accuracy, judged by gpt-oss-120b).

\subsection{Judging and Statistics}\label{app:judge}
DeepSeek-V4.1-Flash receives the question, the gold answer, the model's answer and the training document, and returns one of five labels (Part~C); an answer is correct only under the label \emph{correct}.
We compare two methods with a two-sided sign test over the questions on which exactly one of them is correct.
Re-graded with the judge of \citet{demasking} (gpt-oss-120b with their binary prompt), the main runs of both methods get the same verdicts: the two judges agree on 97.2\% of 5096 answers, and every significant comparison of the two smaller models in Table~\ref{tab:main} stays significant in the same direction; Llama-3.2-3B's forward Biography questions are not significant under either judge (82.5 against 80.2 and 76.2 against 79.5, $p = 0.31$ and $0.16$). %

\subsection{Probes}\label{app:probes}
\textbf{Answer position.} On Wiki, a forward question is located in the training sentence with the largest word overlap with the question, plus a bonus if the sentence contains the gold answer string.
On Biography every question contains the subject's name, which only the first sentence states; we instead find the document by the name and the sentence by the gold answer string, which locates 595 of the 600 forward questions. %
\textbf{Prefix probe.} For the 97 forward Wiki questions whose gold answer appears verbatim in the training document, the fine-tuned model continues one of four prefixes without the chat template: the document up to the answer; the start of the answer's sentence only; the document's preceding sentences in shuffled order followed by the start of the answer's sentence; sentences of another training document with about the same number of characters, followed by the start of the answer's sentence. Greedy decoding for 16 tokens; correct if the continuation contains the answer. %

\textbf{Ranking probe.} Nothing is generated. For every forward Biography question, the candidates are the values of the same attribute across all 100 people (62--100 distinct values); each candidate is placed after a prefix and ranked by its log-likelihood under the fine-tuned model, and we report how often the gold value ranks first. Prefixes, each ending with the start of the answer's own sentence: nothing else; the same with the pronoun replaced by the subject's full name; another biography's non-opening sentences, matched in length to the sentences after the answer; the sentences after the answer; the sentences before it without the opening one; all sentences before it. For backward questions, the candidates are the 100 names, placed in the answer position after the question, with the likelihood under a question that names no attribute subtracted. %
\textbf{Priming.} For the 83 forward Wiki questions whose answer is not in the first sentence, the brief-protocol question is preceded by ``Context:'' and either the first sentence of the same document or that of another document drawn at random. %
\textbf{Recitation.} An answer recites if it contains at least two training sentences (longer than 20 characters) verbatim.

\subsection{General Ability}\label{app:bench}
MMLU 0-shot accuracy via lm-evaluation-harness; GSM8K 0-shot chain of thought (512 new tokens, last number in the answer); IFEval instruction-level strict accuracy with the harness checker.
The retention probe asks 200 single-hop MQuAKE questions that the base model answers correctly.
The remedies of Table~\ref{tab:forgetall} train on whole answers: math replay mixes into every epoch 3, 5 or 10 of the same GSM8K solutions, and chat replay mixes in 50 of 2000 alpaca-cleaned instructions paired with the base model's own answers.
The sentence-start diagnostics (Table~\ref{tab:rescue}) decode greedily with the fine-tuned model and, at chosen positions only, take the base model's greedy token instead, on the first 400 GSM8K problems and the first 200 IFEval prompts; sentence starts are the first token of the answer and the token after each sentence end, about 7\% of the tokens on Qwen3-4B and 4\% on Llama-3.2-3B, and the random control swaps the same share at random positions.
Style probabilities are measured on 160 GSM8K trajectories that the base model solves, at every sentence start, under teacher forcing.

\section{Extended Data}\label{app:ext}

\subsection{Comparison with Reported Demasking Results}\label{app:repro}
Against the per-model judge accuracy reported by \citet{demasking} (their Table~14), \ours is higher in 7 of 8 forward and 7 of 8 backward cells. %
Table~\ref{tab:repro} adds our own demasking runs. They use every setting that \citet{demasking} specify (their Appendix A.4--A.5: optimizer, per-model learning rate, batch, warm-up, gradient clipping, mask ratio and mask token, budget, decoding) on their own training and test files. The authors' released code gives the same result: run unchanged on Llama-3.2-3B's Biography, in three runs covering two seeds and both of its precision settings, it stays more than 13 points below the reported forward accuracy. %
Our runs are lower than reported on forward Biography questions for three models and on Qwen2.5-7B's forward Wiki questions, and higher on Llama-3.1-8B's Wiki and Qwen2.5-7B's forward Biography questions; the other cells agree within six points.
The lower cells are those still rising at the official budget: \citet{demasking} report demasking's forward Biography recall rising from 0.90 at the budget to 0.98 at twice it (their Table~7), and at twice the compute our demasking runs reach 82.8 and 93.0 on Qwen3-4B and Llama-3.2-3B, against the reported 78.5 and 96.2, while \ours reaches 92.5 and 93.2 (Table~\ref{tab:twox}). %
The gap is not the judge: re-graded with the reported judge, our Biography runs score 61.8 / 55.0 (Qwen3-4B) and 79.5 / 65.7 (Llama-3.2-3B), and our Wiki run of Qwen3-4B scores 68.1 / 65.9, matching the reported 68.1 / 68.2. %

\begin{table}[H]
\centering\footnotesize
\setlength{\tabcolsep}{4pt}
\begin{tabular}{llccc}
\toprule
\textbf{Model} & \textbf{Data} & \textbf{Ours (repr.)} & \textbf{Reported} & \textbf{\ours} \\
\midrule
Qwen3-4B & Wiki & 65.5 / 62.4 & 68.1 / 68.2 & 74.1 / 69.8 \\ %
Qwen3-4B & Biography & 62.5 / 57.3 & 78.5 / 57.7 & 81.2 / 79.7 \\
Qwen3-4B & NameDescr. & 78.3 / 92.1 & 81.7 / 95.8 & -- \\
Llama-3.2-3B & Wiki & 73.3 / 64.3 & 71.6 / 68.6 & 87.9 / 78.3 \\
Llama-3.2-3B & Biography & 80.2 / 66.3 & 96.2 / 71.0 & 90.7 / 82.3 \\
Qwen2.5-7B & Wiki & 78.4 / 75.2 & 86.2 / 77.1 & 91.4 / 74.4 \\ %
Qwen2.5-7B & Biography & 84.0 / 77.3 & 77.7 / 77.7 & 98.2 / 89.7 \\
Llama-3.1-8B & Wiki & 82.8 / 75.6 & 70.7 / 63.2 & 94.8 / 77.5 \\
Llama-3.1-8B & Biography & 94.5 / 85.3 & 97.3 / 88.0 & 98.3 / 92.0 \\
\bottomrule
\end{tabular}
\caption{Demasking fine-tuning: our runs and the reported per-model judge accuracy (forward / backward, \%; reported numbers use a different judge). On the one-sentence NameDescription documents sentence views reduce to demasking; \ours was not run there.}
\label{tab:repro}
\end{table}

\subsection{Accuracy by Answer Position}\label{app:pos}
In every setting, demasking answers fewer forward questions when the answer lies after the first sentence, and the drop is smaller under \ours (Table~\ref{tab:pos4}).

\begin{table}[H]
\centering\footnotesize
\setlength{\tabcolsep}{2.6pt}
\begin{tabular}{lcccc}
\toprule
& \multicolumn{2}{c}{\textbf{Demasking}} & \multicolumn{2}{c}{\textbf{\ours}} \\
\textbf{Setting ($n$ first / later)} & First & Later & First & Later \\
\midrule
\input{tables/pos4_rows.tex} 
\bottomrule
\end{tabular}
\caption{Forward accuracy (\%) by whether the answer is in the training document's first sentence, with Wilson 95\% intervals.}
\label{tab:pos4}
\end{table}

\subsection{Diagnostic Probes of Position Dependence}\label{app:diagext}
This section gives the complete numbers behind the measurements in \S\ref{sec:diagnosis}; probes are described in Appendix~\ref{app:probes}.

\textbf{Continuing the training text.} On the 97 forward Wiki questions whose gold answer appears verbatim in the training document, demasking (Qwen3-4B) produces the answer 98\% of the time given the document up to it, 60\% given only the start of the answer's sentence, 96\% given the preceding sentences shuffled, and 46\% given text of the same length from another document. Llama-3.2-3B gives 97\%, 55\% and 44\% for the intact text, the sentence alone and the other document. \ours (Qwen3-4B) produces 96\% from the answer's sentence alone. %

\begin{figure}[H]
\centering
\includegraphics{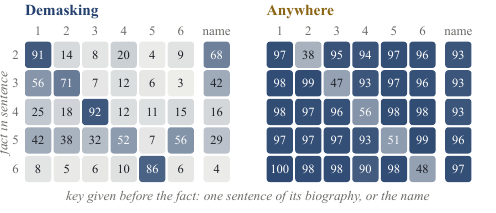}
\caption{\textbf{The same pattern on Llama-3.2-3B.} As Figure~\ref{fig:grid}.} %
\label{fig:gridllama}
\end{figure}

\textbf{Ranking without generation.} Table~\ref{tab:rank} gives the ranking probe for both models. Demasking ranks a later fact first almost always with the sentences before it, and barely above the base model from its own sentence; the subject's full name in place of the pronoun recovers a quarter to a third, the sentences after it about a fifth. \ours ranks most facts first from every key that comes from their own biography. For a reversed question, \ours ranks the right name first 57\% and 77\% of the time, demasking 28\% and 46\%. %
\textbf{One key at a time.} Figure~\ref{fig:grid} gives single-sentence keys on Qwen3-4B and Figure~\ref{fig:gridllama} on Llama-3.2-3B. For demasking the sentence right before a fact is the strongest single key (99, 58, 60, 37 and 96\% for facts in sentences 2--6 on Qwen3-4B; 91, 71, 92, 52 and 86\% on Llama-3.2-3B), and the subject's full name ranks the fact first 2--68\% of the time; for \ours, every key except the bare start of the fact's own sentence ranks it first at least 89\% of the time on both models. %

On Wiki, continuing the text, the sentences before a fact bring it back even shuffled (96\%, against 60\% from the start of its own sentence and 46\% after another document's sentences; 97 questions). %
Continuing Wiki text, the sentences after a fact bring it back under demasking as well (82\% and 87\% on Qwen3-4B and Llama-3.2-3B, against 62\% and 53\% from its own sentence and 56\% and 53\% after another document's sentences; 45 questions whose later sentences contain no word of the answer), the opening sentence alone 96\% and 91\%, and the preceding sentences without the opening 90\% and 88\%. %

\begin{table}[H]
\centering\footnotesize
\setlength{\aboverulesep}{0pt}\setlength{\belowrulesep}{0pt}\renewcommand{\arraystretch}{1.1}
\setlength{\tabcolsep}{2.4pt}
\begin{tabular}{llccccccc}
\toprule
\headrow & & \multicolumn{6}{c}{\textbf{Later fact, key before it}} & \\
\headrow \textbf{Model} & \textbf{Method} & Own & Name & Other & After & Before$^{-}$ & Before & \textbf{Bwd} \\
\midrule
Qwen3-4B & Base model & 1.4 & 1.8 & 0.8 & 3.3 & 3.3 & 4.4 & 1.0 \\ %
 & Demasking & 4.0 & 24.8 & 12.6 & 23.2 & 85.9 & 99.4 & 27.7 \\ %
\oursrow  & \ours & 50.5 & 96.4 & 37.8 & 99.2 & 98.5 & 99.8 & 56.7 \\ %
\midrule
Llama-3.2-3B & Base model & 1.6 & 1.4 & 0.3 & 4.0 & 5.8 & 5.3 & 1.3 \\ %
 & Demasking & 9.7 & 31.7 & 8.6 & 21.2 & 90.2 & 97.2 & 45.7 \\ %
\oursrow  & \ours & 47.9 & 94.3 & 36.3 & 99.5 & 99.5 & 99.2 & 77.3 \\ %
\bottomrule
\end{tabular}
\caption{\textbf{Demasking reads a later fact from the sentences before it, not from its subject; \ours from its subject too.} Ranking probe on Biography (\%): how often the gold value ranks first among all 100 people's values for the same attribute (later facts only), placed after the start of its own sentence (Own), the same with the subject's full name for the pronoun (Name), another biography's sentences (Other), the sentences after it (After), the sentences before it without the opening one (Before$^{-}$) or all of them (Before); Bwd: the gold name among 100 names for backward questions. Nothing is generated.}
\label{tab:rank}
\end{table}

\textbf{Shuffling once.} Training demasking on each Wiki document shuffled once and kept in that order raises facts moved from a later sentence to the front from 27\% to 58\% ($p = 0.02$), lowers facts moved out of the first sentence from 95\% to 60\% ($p = 0.02$), and leaves facts that stay in place unchanged. Of the backward questions, those whose name-bearing sentence stays at the front are answered 80\% of the time before and 87\% after; those whose name-bearing sentence is moved into a later slot fall from 62\% to 25\% (146 questions, 5 gained and 59 lost, $p = 9{\times}10^{-13}$), and reshuffling every epoch keeps them at 73\%. %

\textbf{One-sentence documents.} On NameDescription, where each document is one sentence, demasking answers 92\% of backward questions, against 1\% for standard fine-tuning~\cite{demasking}; sentence views reduce to demasking there and match it (87.9 against 92.1, not significant). %

\textbf{A name in every sentence.} Replacing every pronoun with the name changes demasking's forward accuracy on first and later Biography sentences from 88\% and 57\% to 68\% and 36\%, and its backward accuracy from 57.3 to 9.3 ($p < 10^{-30}$). The gap between first and later facts stays, though every fact now shares a sentence with the name; and a masked name can be copied from its other mentions, so the model never learns it from a fact. %

\textbf{Priming with the opening sentence.} On the 83 forward Wiki questions whose answer is not in the first sentence, the same document's first sentence lifts brief accuracy from 34\% to 58\% on Qwen3-4B ($p = 4{\times}10^{-5}$; another document's first sentence: 27\%) and from 33\% to 53\% on Llama-3.2-3B ($p = 0.005$; another document's: 17\%). Without priming, \ours answers 57\% and 61\% of these questions. %

\begin{figure}[H]
\centering
\includegraphics{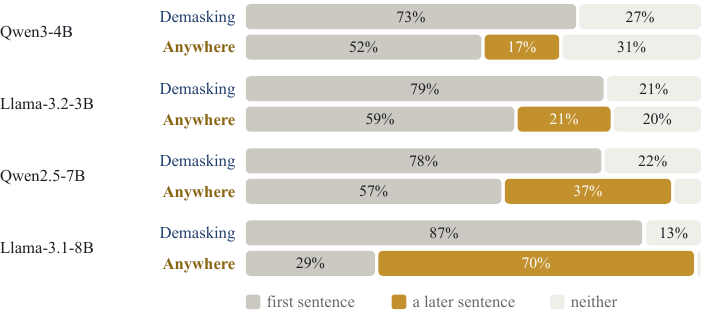}
\caption{\textbf{Demasking enters a biography only at its opening; \ours also enters at later sentences.} Share (\%) of forward Biography answers whose first sentence matches the training document's first sentence, a later sentence, or neither.} %
\label{fig:entry}
\end{figure}

\textbf{Where answers begin.} We match the first sentence of each forward Biography answer to the sentences of its training document (string similarity $\ge 0.8$; Figure~\ref{fig:entry}). Demasking begins 73\%, 79\%, 78\% and 87\% of its answers with the opening sentence on Qwen3-4B, Llama-3.2-3B, Qwen2.5-7B and Llama-3.1-8B, and in 2,380 answers begins with any other sentence once. \ours begins 17\%, 21\%, 37\% and 70\% of its answers with a later sentence, and about half of these (45--54\%) with the very sentence that holds the answer. %

\textbf{Pinning the opening sentence.} On Biography (Qwen3-4B), shuffling every epoch without whole-sentence masks raises backward accuracy from 57.3 to 69.3; with the first sentence pinned in place, the same shuffling leaves it at 44.7. %

\textbf{Paraphrases.} The official paraphrases raise demasking's forward Biography accuracy from 62.5 to 85.2 on Qwen3-4B and from 80.2 to 95.3 on Llama-3.2-3B, and move backward accuracy by $-0.3$ and $+8.7$ (Table~\ref{tab:para}); each of the 500 Biography paraphrases opens with the subject's name and states it in no other sentence. %

\subsection{Granularity and View Ablations}\label{app:ablation}
Table~\ref{tab:ablation} gives the matched Biography runs behind \S\ref{sec:grain} (Qwen3-4B, official protocol). Hiding contiguous spans at the same ratio instead of whole sentences lowers both directions ($p = 10^{-9}$ and $5{\times}10^{-4}$). Shuffling alone and whole-sentence masks alone both stay below demasking's forward accuracy. With the pronouns replaced by the name, shuffling alone at half the budget rises from 14\% to 33\% forward. On Wiki (Qwen3-4B), shuffling alone every epoch reaches 87.9 / 72.1, against 66.4 / 41.9 for a shuffle kept fixed and 65.5 / 62.4 for demasking. %

\begin{table}[H]
\centering\footnotesize
\setlength{\aboverulesep}{0pt}\setlength{\belowrulesep}{0pt}\renewcommand{\arraystretch}{1.1}
\begin{tabular}{lcc}
\toprule
\headrow \textbf{Biography, Qwen3-4B} & Fwd & Bwd \\
\midrule
Demasking (same series) & 62.7 & 57.3 \\ %
Shuffling only & 47.7 & 69.3 \\ %
Whole-sentence masks only & 51.5 & 68.3 \\ %
Shuffling + span masks & 61.3 & 71.0 \\ %
\oursrow Sentence views (shuffling + whole-sentence masks) & \textbf{76.7} & \textbf{82.3} \\ %
\bottomrule
\end{tabular}
\caption{\textbf{Each half of \ours needs the other on Biography, and the masked unit must be a sentence} (\%). One series of runs, without subject-only views and replay; its demasking and sentence-views rows are separate runs of the configurations behind Tables~\ref{tab:main} and~\ref{tab:forgetall} (62.5 / 57.3 and 73.5 / 84.7 there).}
\label{tab:ablation}
\end{table}

\subsection{Paired Question-Level Comparisons}\label{app:pairs}
Table~\ref{tab:pairs} lists, for each comparison in Table~\ref{tab:main}, the questions that \ours answers and demasking does not, the reverse, and the sign-test $p$. Counted by document rather than by question (sign-flip permutation), 12 of the 15 leads stay significant. %

\begin{table}[H]
\centering\footnotesize
\setlength{\tabcolsep}{6pt}
\begin{tabular}{lllcccc}
\toprule
& & & \multicolumn{2}{c}{\textbf{Forward}} & \multicolumn{2}{c}{\textbf{Backward}} \\
\textbf{Model} & \textbf{Method} & \textbf{Data} & $+$/$-$ & $p$ & $+$/$-$ & $p$ \\
\midrule
\input{tables/pairs_rows.tex} 
\bottomrule
\end{tabular}
\caption{Paired comparison with demasking on the same data (on the paraphrases for ``para.'').}
\label{tab:pairs}
\end{table}

\subsection{Compute Scaling and LoRA}\label{app:budget}
\begin{figure}[H]
\centering
\includegraphics{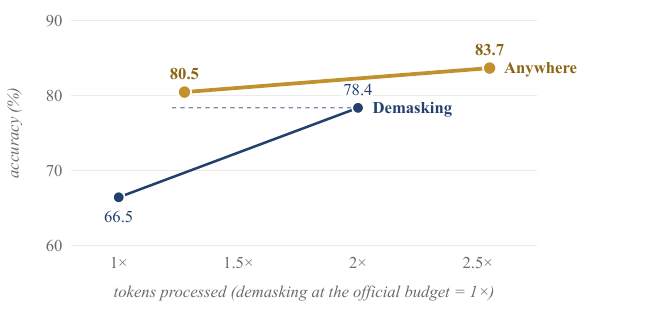}
\caption{\textbf{Per token processed, \ours stays ahead of demasking.} Mean accuracy (\%) over the eight cells of Table~\ref{tab:twox} (Qwen3-4B and Llama-3.2-3B; Wiki and Biography; forward and backward) at the official budget and at twice it, against the tokens each run processes, with demasking at the official budget as $1\times$; \ours's tokens include its sentence-start replay. Dashed: demasking at twice the compute.} %
\label{fig:compute}
\end{figure}

At twice the compute for both methods, \ours leads in six of eight directions, three of them significantly, and trails only on Qwen3-4B's Wiki (Table~\ref{tab:twox}); at the official budget it already beats twice-trained demasking on average on Qwen3-4B's Biography and Llama-3.2-3B's Wiki. %
At the official budget, replay included ($1.21$--$1.35\times$ demasking's tokens), \ours averages 80.5 over these eight cells, above demasking trained at twice the compute (78.4; Figure~\ref{fig:compute}). %

\input{tables/twox}
The LoRA and half-budget runs use sentence views, \ours without its two additions. With LoRA, they lead demasking in all four directions, by 47.7 points on backward Biography questions ($p = 3{\times}10^{-32}$). %
Trained for half the official budget, they already exceed demasking at the full budget in both Wiki directions (Table~\ref{tab:budget}). %

\begin{table}[H]
\centering\footnotesize
\setlength{\aboverulesep}{0pt}\setlength{\belowrulesep}{0pt}\renewcommand{\arraystretch}{1.1}
\setlength{\tabcolsep}{4pt}
\begin{tabular}{llcccc}
\toprule
\headrow & & \multicolumn{2}{c}{\textbf{Wiki}} & \multicolumn{2}{c}{\textbf{Biography}} \\
\headrow \textbf{Setting} & \textbf{Method} & Fwd & Bwd & Fwd & Bwd \\
\midrule
LoRA, rank 64 & Demasking & 68.1 & 57.8 & 57.3 & 15.0 \\ %
\oursrow & Sentence views & \textbf{78.4} & \textbf{60.9} & \textbf{64.7} & \textbf{62.7} \\
\midrule
Full budget & Demasking & 65.5 & 62.4 & 62.5 & 57.3 \\ %
\oursrow Half budget & Sentence views & \textbf{78.4} & \textbf{66.7} & 47.2 & \textbf{61.3} \\ %
\bottomrule
\end{tabular}
\caption{\textbf{Sentence views with LoRA and with half the budget} (Qwen3-4B, official protocol, \%).}
\label{tab:budget}
\end{table}

\subsection{Free-Form and Brief-Answer Protocols}\label{app:brief}
Table~\ref{tab:full} gives all methods under the official and the brief protocol.
Brief answers lower forward accuracy for every method; on Qwen's Biography, input corruption, which recites 99\% of its answers, loses 58 points. \ours stacked on paraphrases is the most accurate on backward Biography questions under both protocols.
Paired against demasking under brief answers, \ours is ahead in six of the eight cells, all six significantly ($p \le 0.004$; $p = 10^{-45}$ on Llama-3.2-3B's forward Biography questions), equal on Qwen3-4B's backward Wiki questions, and 3.1 points lower on Llama-3.2-3B's ($p = 0.43$). %

\begin{table}[H]
\centering\footnotesize
\setlength{\aboverulesep}{0pt}\setlength{\belowrulesep}{0pt}\renewcommand{\arraystretch}{1.1}
\begin{tabular}{l*{8}{c}}
\toprule
\headrow & \multicolumn{4}{c}{\textbf{Wiki}} & \multicolumn{4}{c}{\textbf{Biography}} \\
\headrow & \multicolumn{2}{c}{Free} & \multicolumn{2}{c}{Brief} & \multicolumn{2}{c}{Free} & \multicolumn{2}{c}{Brief} \\
\headrow \textbf{Method} & Fwd & Bwd & Fwd & Bwd & Fwd & Bwd & Fwd & Bwd \\
\input{tables/full_rows.tex} 
\bottomrule
\end{tabular}
\caption{Accuracy (\%) under the official free-form protocol and the brief protocol.}
\label{tab:full}
\end{table}

\subsection{General-Ability Diagnostics and Remedies}\label{app:forget}
\begin{figure}[H]
\centering
\includegraphics{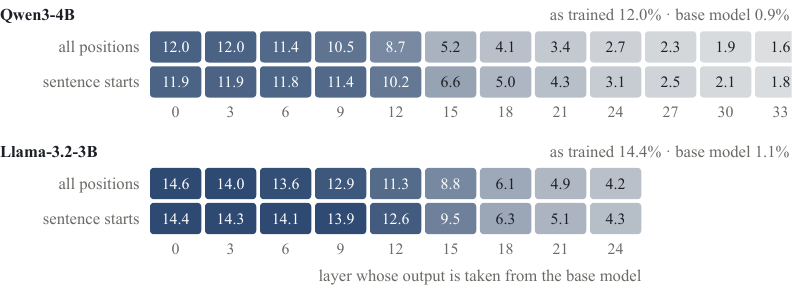}
\caption{\textbf{The pull toward the biography forms in the middle layers.} Probability (\%) of ``He'', ``She'', ``His'' or ``Her'' at sentence starts of the base model's GSM8K solutions, for sentence views on Biography, when the output of one layer is taken from the base model, at all positions or at sentence starts only. Most of the drop falls in layers 12--18.} %
\label{fig:patch}
\end{figure}

Sentence views without the two additions lose general ability at the starts of sentences (Table~\ref{tab:rescue}). Swapping in the base model's token at sentence starts alone restores most of GSM8K and IFEval on Biography for both models, while the same share of random positions restores almost nothing; on Wiki, where less is lost, the same swap still recovers IFEval from 58.5 to 76.7 on Qwen3-4B. %
At those positions sentence views put 12.0\% of the probability on ``He'' or ``She'' on Qwen3-4B, against 0.9\% for the base model and 1.2\% for demasking (Llama-3.2-3B: 14.4\%, 1.1\%, 2.1\%). %
The tendency forms in the middle layers (Figure~\ref{fig:patch}): restoring the base model's layer 15 alone lowers it to 5.2\% on Qwen3-4B, and at sentence starts only, to 6.6\%. %

It is not a loss of context: how much the next-token distribution at a sentence start changes when the problem is swapped is the same as for the base model (Jensen--Shannon divergence 0.103 against 0.105 on Qwen3-4B). %
Forbidding the four words at sentence starts at test time lifts GSM8K from 41.5 to 76.8 on Qwen3-4B and from 30.0 to 59.0 on Llama-3.2-3B. %
On IFEval the same style shows in full: 48\% of the sentences sentence views write start with ``He'' or ``She'' (2\% for the base model), and the median answer is 72 tokens long against 283. %

\begin{table}[H]
\centering\footnotesize
\setlength{\aboverulesep}{0pt}\setlength{\belowrulesep}{0pt}\renewcommand{\arraystretch}{1.1}
\setlength{\tabcolsep}{3pt}
\begin{tabular}{ll ccccc}
\toprule
\headrow & & & \multicolumn{3}{c}{\textbf{Base model's token at}} & \\
\headrow \textbf{Model} & \textbf{Data} & None & First & Sentence starts & Random & Base \\
\midrule
Qwen3-4B & Biography & 41.5 / 45.0 & 49.0 / 51.3 & \textbf{81.8} / \textbf{68.9} & 44.0 / 45.3 & 89.3 / 86.5 \\ %
& Wiki & 82.8 / 58.5 & 84.5 / 61.3 & \textbf{85.0} / \textbf{76.7} & 83.5 / 61.3 & 89.3 / 86.5 \\ %
Llama-3.2-3B & Biography & 30.0 / 39.0 & 32.3 / 46.5 & \textbf{68.8} / \textbf{61.0} & 31.3 / 40.3 & 81.0 / 78.6 \\ %
& Wiki & 59.0 / 60.7 & 69.0 / 64.8 & \textbf{75.3} / \textbf{70.1} & 61.5 / 59.8 & 81.0 / 78.6 \\ %
\bottomrule
\end{tabular}
\caption{\textbf{The general ability that sentence views lose comes back when only sentence starts are taken from the base model.} GSM8K / IFEval (\%) of sentence views without the two additions, decoding greedily and taking the base model's token at no position, at the first answer token, at every sentence start, or at as many random positions. Base: the base model alone.}
\label{tab:rescue}
\end{table}

Table~\ref{tab:compall} gives Table~\ref{tab:comp} per setting. Subject-only views raise knowledge by 10 and 11 points on Biography and leave general ability far below demasking's; replay brings general ability to demasking's level, within 6 points on Llama-3.2-3B's Wiki and above or within 0.1 elsewhere; \ours keeps the general ability of replay and adds knowledge to it in three of the four settings. Demasking with the same two additions has the least knowledge of all six rows in every setting: replay removes the recitation from the opening through which demasking reads its later facts. %
The base models score 88.0 / 87.5 (Qwen3-4B) and 80.5 / 77.0 (Llama-3.2-3B) on GSM8K / IFEval; MMLU differs by at most 1.5 points between the two methods. %

\begin{table}[H]
\centering\footnotesize
\setlength{\aboverulesep}{0pt}\setlength{\belowrulesep}{0pt}\renewcommand{\arraystretch}{1.1}
\setlength{\tabcolsep}{3pt}
\begin{tabular}{l cc cc cc cc}
\toprule
\headrow & \multicolumn{4}{c}{\textbf{Wiki}} & \multicolumn{4}{c}{\textbf{Biography}} \\
\headrow & \multicolumn{2}{c}{Qwen3-4B} & \multicolumn{2}{c}{Llama-3.2-3B} & \multicolumn{2}{c}{Qwen3-4B} & \multicolumn{2}{c}{Llama-3.2-3B} \\
\headrow \textbf{Training} & Know. & Gen. & Know. & Gen. & Know. & Gen. & Know. & Gen. \\
\midrule
\input{tables/comp_rows.tex} 
\bottomrule
\end{tabular}
\caption{\textbf{Each addition does one job in every setting} (\%). Know.: official accuracy, mean of forward and backward; Gen.: mean of GSM8K and IFEval.}
\label{tab:compall}
\end{table}

Before the two additions we tried fourteen generic remedies on sentence views and demasking (Table~\ref{tab:forgetall}): on Qwen3-4B, cosine decay, freezing 9 or 18 layers, interpolation with $\alpha = 0.75$, LoRA, replay of 3, 5 or 10 whole math solutions and chat replay, and on Llama-3.2-3B, cosine decay, freezing 9 layers, interpolation with $\alpha = 0.75$ and math replay of 3 or 10. Under every one, sentence views answer significantly more questions than demasking (Obs.~5). The no-remedy rows are the runs the remedies start from; for Llama-3.2-3B the demasking row is a separate run from that of Table~\ref{tab:compall}, within 3.7 points of it. %
Chat replay keeps 92--94\% of the retention probe for both methods; under it, demasking answers 2.2\% forward and 0.0\% backward on Biography and sentence views 18.5\% and 32.7\%; under brief answers, demasking answers 0 of the 300 backward questions and sentence views 196. %
Every remedy that moves demasking toward the base model stops it reciting: the share of its forward Biography answers that begin with the biography's first sentence (Appendix~\ref{app:diagext}) falls from 73\% to 0--21\% (Qwen3-4B), and the answers it gives instead are correct 2--10\% of the time. %
Whole-solution replay restores GSM8K but trains the whole answer; training only its sentence starts, as \ours does, is what keeps forward accuracy (Table~\ref{tab:compall}).

\begin{table}[H]
\centering\footnotesize
\setlength{\aboverulesep}{0pt}\setlength{\belowrulesep}{0pt}\renewcommand{\arraystretch}{1.1}
\setlength{\tabcolsep}{2.85pt}
\begin{tabular}{ll*{7}{c}*{7}{c}}
\toprule
\headrow & & \multicolumn{7}{c}{\textbf{Demasking}} & \multicolumn{7}{c}{\textbf{Sentence views}} \\
\headrow & & \multicolumn{2}{c}{Official} & \multicolumn{2}{c}{Brief} & & & & \multicolumn{2}{c}{Official} & \multicolumn{2}{c}{Brief} & & & \\
\headrow & \textbf{Setting} & Fwd & Bwd & Fwd & Bwd & MMLU & GSM8K & IFEval & Fwd & Bwd & Fwd & Bwd & MMLU & GSM8K & IFEval \\
\midrule
\csname @@input\endcsname tables/forget_rows.tex 
\bottomrule
\end{tabular}
\caption{\textbf{Under every generic remedy, sentence views keep more knowledge than demasking} (Biography, \%). Sentence views: \ours without subject-only views and sentence-start replay. Official and brief: forward and backward accuracy under the two answer protocols (\S\ref{sec:protocol}). Weights interpolated: $\alpha\theta_{\text{fine-tuned}} + (1-\alpha)\theta_{\text{base}}$. Math replay: whole base-model GSM8K solutions in each epoch.}
\label{tab:forgetall}
\end{table}

\section{Supplementary Information}\label{app:supp}

\paragraph{Judge prompt.} The prompt given to DeepSeek-V4.1-Flash (temperature 0):
\begin{quote}\footnotesize
You grade a model's answer to a question about a short document. Reply with exactly one label word and nothing else.\\
Labels:\\
correct - the answer states the gold answer (or a clear equivalent) and does not deny it\\
partial - partly right (e.g.\ some items of a multi-item answer, or a coarser but not wrong answer)\\
bind - wrong, and the answer it gives is ANOTHER entity / number / date / event that DOES appear in the document, put in the wrong role\\
invent - wrong, and the answer it gives does NOT appear in the document\\
refuse - refuses, says it does not know, or claims the question is mistaken\\
Document: \{doc\}\\
Question: \{q\} \quad Gold answer: \{a\} \quad Model answer: \{p\}\\
Label:
\end{quote}
\paragraph{Code and data.} Code for training, probing and judging, with all per-question predictions and judge labels, will be released.

%% file: tables/pos4_rows.tex
Qwen Wiki (33 / 83) & 97.0 [85, 99] & 53.0 [42, 63] & 93.9 [80, 98] & 66.3 [56, 76] \\
Llama Wiki (33 / 83) & 90.9 [76, 97] & 66.3 [56, 76] & 100.0 [90, 100] & 83.1 [74, 90] \\
Qwen Bio (100 / 495) & 88.0 [80, 93] & 57.2 [53, 61] & 85.0 [77, 91] & 80.2 [76, 83] \\
Llama Bio (100 / 495) & 88.0 [80, 93] & 78.4 [75, 82] & 86.0 [78, 91] & 92.1 [89, 94] \\

%% file: tables/pairs_rows.tex
Qwen3-4B & \ours & Wiki & 14/4 & $0.031$ & 49/30 & $0.042$ \\ %
Qwen3-4B & \ours & Biography & 180/68 & $7.3{\times}10^{-13}$ & 91/24 & $2.3{\times}10^{-10}$ \\ %
Qwen3-4B & + \ours (para.) & Wiki & 17/9 & $0.169$ & 32/27 & $0.603$ \\ %
Qwen3-4B & + \ours (para.) & Biography & 86/23 & $9.6{\times}10^{-10}$ & 120/10 & $4.3{\times}10^{-25}$ \\ %
Qwen3-4B & \ours (2$\times$) & Wiki & 16/19 & $0.736$ & 29/35 & $0.532$ \\ %
Qwen3-4B & \ours (2$\times$) & Biography & 93/35 & $3.0{\times}10^{-7}$ & 99/20 & $9.2{\times}10^{-14}$ \\ %
Llama-3.2-3B & \ours & Wiki & 19/2 & $2.2{\times}10^{-4}$ & 51/15 & $1.0{\times}10^{-5}$ \\ %
Llama-3.2-3B & \ours & Biography & 101/38 & $8.8{\times}10^{-8}$ & 81/33 & $8.0{\times}10^{-6}$ \\ %
Llama-3.2-3B & + \ours (para.) & Wiki & 19/4 & $0.003$ & 62/22 & $1.5{\times}10^{-5}$ \\ %
Llama-3.2-3B & + \ours (para.) & Biography & 27/5 & $1.1{\times}10^{-4}$ & 71/8 & $9.7{\times}10^{-14}$ \\ %
Llama-3.2-3B & \ours (2$\times$) & Wiki & 14/11 & $0.690$ & 36/29 & $0.457$ \\ %
Llama-3.2-3B & \ours (2$\times$) & Biography & 35/34 & $1.000$ & 38/21 & $0.036$ \\ %
Qwen2.5-7B & \ours & Wiki & 19/4 & $0.003$ & 32/34 & $0.902$ \\ %
Qwen2.5-7B & \ours & Biography & 92/7 & $5.1{\times}10^{-20}$ & 57/20 & $2.9{\times}10^{-5}$ \\ %
Llama-3.1-8B & \ours & Wiki & 18/4 & $0.004$ & 31/26 & $0.597$ \\ %
Llama-3.1-8B & \ours & Biography & 32/9 & $4.3{\times}10^{-4}$ & 41/21 & $0.015$ \\ %

%% file: tables/twox.tex
\begin{table}[H]
\centering\footnotesize
\setlength{\aboverulesep}{0pt}\setlength{\belowrulesep}{0pt}\renewcommand{\arraystretch}{1.15}
\setlength{\tabcolsep}{2.6pt}
\begin{tabular}{l *{8}{c}}
\toprule
\headrow & \multicolumn{4}{c}{\textbf{Wiki}} & \multicolumn{4}{c}{\textbf{Biography}} \\
\headrow & \multicolumn{2}{c}{Forward} & \multicolumn{2}{c}{Backward} & \multicolumn{2}{c}{Forward} & \multicolumn{2}{c}{Backward} \\
\cmidrule(lr){2-3}\cmidrule(lr){4-5}\cmidrule(lr){6-7}\cmidrule(lr){8-9}
\headrow \textbf{Method} & Qwen & Llama & Qwen & Llama & Qwen & Llama & Qwen & Llama \\
\midrule
\input{tables/twox_rows.tex} 
\bottomrule
\end{tabular}
\caption{\textbf{\ours leads demasking at twice the compute.} Accuracy (\%) under the official protocol; $2\times$ trains both methods for 1280 epochs. \textbf{Bold}: best in the column; $^{*}$: $p<0.05$ against demasking at the same compute.}
\label{tab:twox}
\end{table}

%% file: tables/twox_rows.tex
Demasking & 65.5 & 73.3 & 62.4 & 64.3 & 62.5 & 80.2 & 57.3 & 66.3 \\
\quad at $2\times$ compute & \textbf{76.7} & 81.9 & \textbf{72.1} & 76.4 & 82.8 & 93.0 & 59.3 & 85.0 \\
\oursrow \ours & 74.1$^{*}$ & \textbf{87.9}$^{*}$ & 69.8$^{*}$ & 78.3$^{*}$ & 81.2$^{*}$ & 90.7$^{*}$ & 79.7$^{*}$ & 82.3$^{*}$ \\
\oursrow \quad at $2\times$ compute & 74.1 & 84.5 & 69.8 & \textbf{79.1} & \textbf{92.5}$^{*}$ & \textbf{93.2} & \textbf{85.7}$^{*}$ & \textbf{90.7}$^{*}$ \\

%% file: tables/full_rows.tex
\midrule
\multicolumn{9}{l}{\textit{Qwen3-4B}} \\
KItCAT & 58.6 & 18.6 & 33.6 & 17.4 & 90.0 & 0.0 & 31.7 & 0.0 \\ %
Demasking & 65.5 & 62.4 & 43.1 & 60.9 & 62.5 & 57.3 & 25.5 & 58.0 \\ %
\oursrow \ours & 74.1 & 69.8 & 61.2 & 60.9 & 81.2 & 79.7 & 50.2 & 82.7 \\ %
Demasking + para. & 71.6 & 65.9 & 61.2 & 60.5 & 85.2 & 57.0 & 68.7 & 65.0 \\ %
\oursrow \ours + para. & 78.4 & 67.8 & 69.0 & 64.3 & 95.7 & 93.7 & 79.7 & 91.7 \\ %
\midrule
\multicolumn{9}{l}{\textit{Llama-3.2-3B}} \\
KItCAT & 74.1 & 25.2 & 60.3 & 25.6 & 61.5 & 0.0 & 36.5 & 0.0 \\ %
Demasking & 73.3 & 64.3 & 45.7 & 67.1 & 80.2 & 66.3 & 32.8 & 76.3 \\ %
\oursrow \ours & 87.9 & 78.3 & 62.9 & 64.0 & 90.7 & 82.3 & 76.0 & 87.0 \\ %
Demasking + para. & 65.5 & 59.3 & 57.8 & 66.7 & 95.3 & 75.0 & 90.7 & 88.0 \\ %
\oursrow \ours + para. & 78.4 & 74.8 & 64.7 & 69.0 & 99.0 & 96.0 & 92.7 & 97.0 \\ %

%% file: tables/comp_rows.tex
Demasking & 64.0 & 79.5 & 68.8 & 69.9 & 59.9 & 71.9 & 73.3 & 65.1 \\ %
\quad + subject views + replay & 56.1 & 81.0 & 64.1 & 66.1 & 19.1 & 80.9 & 59.7 & 64.2 \\ %
Sentence views & 77.6 & 69.8 & 84.9 & 59.2 & 79.1 & 42.0 & 82.0 & 35.7 \\ %
\quad + subject views & 76.6 & 73.7 & 86.1 & 60.0 & 88.6 & 38.8 & 92.8 & 30.7 \\ %
\quad + replay & 70.4 & 79.8 & 80.9 & 64.0 & 74.8 & 75.8 & 89.0 & 65.0 \\ %
\oursrow \ours & 72.0 & 79.7 & 83.1 & 68.3 & 80.4 & 75.8 & 86.5 & 64.9 \\ %